\documentclass[journal,comsoc]{IEEEtran}
\usepackage[T1]{fontenc}
\usepackage{cite}

\ifCLASSINFOpdf
   \usepackage[pdftex]{graphicx}
\else
   \usepackage[dvips]{graphicx}
\fi

\usepackage{amsmath}
\usepackage[cmintegrals]{newtxmath}

\usepackage[numbers]{natbib}
\usepackage{booktabs}
\usepackage{multirow}
\usepackage{multicol}
\usepackage{amsmath}
\usepackage{algpseudocode}
\usepackage{mathtools}
\usepackage[linesnumbered,ruled,vlined]{algorithm2e}

\mathchardef\mhyphen="2D

\begin{document}
%
\title{Knowledge Evolution and Multi-aspect Cognitive Integration for Autonomous Robots in Complex Environments}

\author{Hong~Su
\IEEEcompsocitemizethanks{\IEEEcompsocthanksitem H. Su is with the School of Computer Science, Chengdu University of Information Technology, Chengdu, China.\\
 E-mail: suguest@126.com. \\
\protect\\
}
\thanks{}}

\markboth{Journal of \LaTeX\ Class Files,~Vol.~14, No.~8, August~2015}%
{Shell \MakeLowercase{\textit{et al.}}: Bare Demo of IEEEtran.cls for IEEE Communications Society Journals}
%

\maketitle

\begin{abstract}
Autonomous robots in complex environments must progressively acquire and evolve functional knowledge through experience and integrate complementary knowledge to understand encountered objects and events reliably. However, independently acquired knowledge units and even multiple outputs from the same processing mechanism may overlap or conflict, while cognition from a single aspect may remain incomplete. This paper proposes a Knowledge Evolution and Multi-aspect Cognitive Integration (KEMCI) framework for autonomous robots. It represents reusable functional knowledge as semantic functional units, which may be realized by small models, explicit mappings, or LLM-based mechanisms producing one or multiple outputs. The framework continuously evolves relationships among knowledge units and their outputs through commonality-driven abstraction, redundancy consolidation, differentiation of overlapping and conflicting knowledge, and experience-based correction. During application, the robot dynamically activates relevant knowledge from different aspects to corroborate existing judgments, supplement missing information, and correct erroneous recognition. Different contextual factors can also evoke cognition of the same historical event. Controlled simulations using small models and probability or semantic mappings show that KEMCI improves reversed-regime recognition from 48.33\% to 100\%, achieves 96.31\% recognition accuracy and 96.02\% task success in multi-aspect cognition, and improves all-cue event recognition from 65.32\% to 78.66\%.
\end{abstract}


\IEEEpeerreviewmaketitle

\section{Introduction}
\label{sec:introduction}

Autonomous robots operating in complex and changing environments cannot be expected to possess all necessary knowledge in advance. Instead, they need to progressively acquire, reuse and refine functional knowledge through experience and apply it to both familiar and unfamiliar situations. A robot can acquire reusable functional knowledge for recognizing objects, recalling events, predicting environmental responses, and determining appropriate actions. Small models and input--output mappings are representative forms of this knowledge, rather than restrictions on its implementation. A mapping may be realized through an explicit association, an empirical rule, or a large language model (LLM) that generates one or several semantic judgments or proposals from a contextual input. Lifelong compositional learning and robot skill-library learning illustrate the benefits of acquiring and reusing functional knowledge across tasks~\cite{mendez2021lifelong,tziafas2024lrll}. As knowledge accumulates, independently acquired functions and their outputs may exhibit commonality, redundancy, overlap, conflict or complementarity. The robot's cognitive capability therefore increasingly depends on how these relationships evolve and how the functions are applied. In particular, a real-world object or event usually involves several aspects, such as its properties, location, associated activities, and temporal context. Different aspects may provide complementary evidence for the same problem, and different contextual factors may evoke knowledge about the same historical event. Developing an evolving knowledge system and integrating its complementary functions are therefore important for reliable autonomous cognition.

However, existing approaches do not fully address these two requirements together. Modular learning and executable skill libraries facilitate knowledge reuse and composition~\cite{alet2018modular,wang2024voyager}, while incremental concept formation, program abstraction, and knowledge graph refinement provide mechanisms for organizing and correcting acquired knowledge~\cite{ellis2021dreamcoder,paulheim2017refinement}. Nevertheless, independently acquired functions may have equivalent purposes, partially overlapping applicability, or conflicting outputs under particular conditions. Even a single LLM-based function may generate overlapping, complementary or incompatible interpretations in one response or across repeated invocations. Reusing them without examining these relationships may preserve redundancy or lead to inconsistent cognition. Conversely, overlap is not necessarily undesirable because different functions may describe complementary aspects of the same situation. Multimodal learning, active perception, and active feature acquisition address the benefits of combining complementary information and selectively acquiring new evidence~\cite{baltrusaitis2019multimodal,li2021active}. Episodic memory also supports the retrieval of previous experiences through contextual cues~\cite{gorski2011episodic,mohan2014episodic}. These mechanisms provide important foundations, but the evolution of relationships among independently acquired executable knowledge units and their subsequent integration during cognition are often treated as separate problems. Repeatedly consulting one aspect may leave ambiguity unresolved, while a fixed sequence of knowledge activation may be inadequate when the useful aspects change with the current understanding.

This paper proposes a \emph{Knowledge Evolution and Multi-aspect Cognitive Integration} (KEMCI) framework for autonomous robots. KEMCI represents progressively acquired functional knowledge as semantic functional units (SFUs) and maintains an evolving graph of their relationships. It continuously evolves relationships both among distinct units and among concrete outputs, including multiple outputs of the same unit, through commonality-driven abstraction, redundancy consolidation, differentiation of overlapping and conflicting knowledge, and experience-based correction. As experience accumulates, the robot identifies shared functional properties to construct higher-level executable abstractions, consolidates functionally equivalent units, and differentiates overlapping or conflicting knowledge by discovering additional contextual conditions. Conflicts can thus drive differentiation, while context determines the scope of the resulting knowledge. The robot can also correct erroneous outputs or units and revise previously learned relationships when new evidence reveals their limitations. LLMs can guide semantic analysis and candidate generation or directly execute an SFU; small models, explicit mappings and statistical procedures provide alternative realizations. Output-level comparisons distinguish compatible aspects, provisional alternatives and genuinely incompatible claims under the same conditions. Candidate changes are evaluated against supporting evidence, counterexamples, and validation cases before routine application.

When addressing a particular problem, KEMCI progressively activates relevant SFUs from different aspects according to the robot's current understanding and information needs. In its probabilistic realization, expected information gain guides the selection of subsequent aspect-specific mappings, and their outputs update the current belief over possible interpretations. For example, a robot attempting to recall a past purchase may initially recognize an event through its date, but subsequently use knowledge of the purchased equipment, associated activity, and payment information to distinguish similar events or confirm the initial recognition. Even when an initial judgment is correct, complementary knowledge can provide corroborating evidence and supply additional information needed to complete the task. Different contextual cues can also initiate different paths to the recognition of the same historical event. Difficulties encountered during application can, in turn, motivate the refinement of the persistent knowledge library. Thus, knowledge relationship evolution and multi-aspect cognitive integration constitute complementary processes within the proposed framework.

The main contributions of this paper are as follows:
\begin{itemize}
    \item An experience-driven knowledge relationship evolution mechanism that treats relationships among reusable SFUs and their outputs as objects of continued learning, without restricting the underlying implementation to small models. It supports commonality-driven executable abstraction, structural reorganization, redundancy consolidation, differentiation of overlapping and conflicting knowledge, and experience-based correction of outputs, units and previously acquired relationships.
    \item A multi-aspect cognitive integration mechanism that dynamically activates and combines complementary SFUs to corroborate existing judgments, supplement missing information, and correct erroneous recognition. It also enables the same historical event to be recognized through different contextual cues, supporting more comprehensive and reliable task-oriented cognition.
\end{itemize}

The two mechanisms are evaluated separately in controlled simulations using small models and learned mappings as representative implementations; general stochastic LLM-output integration is not evaluated independently. The remainder of this paper is organized as follows. Section~\ref{sec:related_work} reviews related research. Section~\ref{sec:model} describes the KEMCI framework. Section~\ref{sec:verification} presents the experimental configurations, results, and analysis. Finally, the conclusion summarizes the findings and discusses future work.

\section{Related Work}
\label{sec:related_work}

The proposed framework is related to lifelong modular learning, the organization and evolution of knowledge, and the selective integration of complementary information. These areas address different aspects of the ability of an autonomous robot to develop reusable knowledge and apply it to encountered objects, events and tasks.

\subsection{Lifelong Learning and Reusable Functional Knowledge}

Lifelong learning enables a robot to acquire new capabilities without unnecessarily discarding previously acquired knowledge. Modular meta-learning exploits the shared structure of related tasks by learning reusable components and composing them for new tasks, thereby reducing the amount of task-specific training required~\cite{alet2018modular}. Mendez and Eaton extend compositional learning to a sequence of tasks, allowing both the reusable components and their combinations to develop over time~\cite{mendez2021lifelong}. In the robotics domain, LEGION combines incremental task inference and policy learning with a nonparametric Bayesian representation of acquired knowledge, supporting knowledge preservation and skill reuse in lifelong reinforcement learning~\cite{meng2025preserving}. These approaches offer alternatives to training an independent model for every task and provide a foundation for transfer. However, sharing a component or identifying a suitable task composition does not, by itself, determine whether two independently acquired functions are semantically equivalent, partially overlapping, or conflicting under particular conditions. Such distinctions become important when the robot must manage heterogeneous knowledge beyond the representation used for policy learning.

Recent work uses large language models (LLMs) to guide the acquisition and reuse of executable skills. Voyager explores Minecraft and constructs a persistent library of executable programs that can be reused in subsequent tasks~\cite{wang2024voyager}. Lifelong Robot Library Learning (LRLL) develops this idea for robotic manipulation, using past experience, self-guided exploration and skill abstraction to expand a composable library~\cite{tziafas2024lrll}. These systems demonstrate the advantages of retaining executable knowledge rather than repeatedly generating an entire solution. Their emphasis on skill generation and composition is closely related to the acquisition of functional units in KEMCI. Nevertheless, the construction of increasingly capable skills is distinct from systematically discovering and validating semantic relationships among predictive models, association mappings and other knowledge units. For example, two units may respond to a similar situation yet provide different, simultaneously useful judgments rather than interchangeable actions. Skill retrieval and composition alone do not establish whether the units should be consolidated, differentiated or preserved as complementary knowledge.

KEMCI represents reusable functional knowledge as semantic functional units (SFUs), each with an executable function, applicability conditions and supporting experience. A unit may employ a small model, an explicit mapping or an LLM-based processing mechanism; multiple outputs from the same unit may also need to be compared. This representation accommodates heterogeneous learning methods rather than restricting knowledge to neural components or executable action programs. The proposed framework uses experience to continuously evolve relationships among units and their outputs as well as to improve the units themselves. Commonality can motivate an executable abstraction, equivalence can motivate redundancy consolidation, and overlap or conflict can motivate differentiation through additional contextual conditions. Counterexamples can also motivate experience-based correction of an output, a unit or an earlier relationship. LLM-guided proposals are useful for semantic analysis, but statistical discovery and conventional learning remain applicable when sufficient. Thus, the intended contribution is not the invention of modular or lifelong learning, but the explicit treatment of the evolving relationships among reusable functions and their subsequent role in cognition. This flexibility also introduces the cost of maintaining applicability information and validating proposed changes.

\subsection{Knowledge Abstraction, Redundancy and Conflict Resolution}

Incremental concept formation provides an important basis for reorganizing knowledge acquired over time. COBWEB develops a probabilistic classification hierarchy from successive observations, allowing shared properties to be represented and the hierarchy to be updated as additional instances arrive~\cite{fisher1987cobweb}. Such methods avoid treating every new observation as an unrelated case. In a different setting, DreamCoder learns symbolic program abstractions and improves its search policy through alternating library learning and program synthesis~\cite{ellis2021dreamcoder}. Reusable abstractions can reduce repeated program structure and facilitate the solution of new problems. These mechanisms already demonstrate the value of reorganizing acquired knowledge, rather than merely accumulating it. Their principal representations, however, are categories of observations and symbolic programs, respectively. Establishing a semantic abstraction over heterogeneous predictors or mappings, especially when their outputs are probabilistic or have different purposes, requires additional evidence concerning their functional behavior and conditions of applicability.

Knowledge graph refinement and truth maintenance address complementary problems of knowledge consistency. Knowledge graph refinement techniques detect erroneous statements or infer missing entities, types and relationships~\cite{paulheim2017refinement}. They support the maintenance of structured knowledge and can exploit regularities that would be difficult to discover by inspecting statements individually. An assumption-based truth maintenance system represents the assumptions supporting conclusions and identifies inconsistent combinations of assumptions~\cite{dekleer1986atms}. This allows conclusions to be considered in different contexts instead of treating every disagreement as a global inconsistency. However, graph refinement primarily concerns the validity and completeness of represented assertions, while truth maintenance presupposes representations of assumptions and dependencies. Neither objective alone specifies how to discover a new observable factor that explains disagreement between independently trained functions, or how to modify those functions when their behavior is empirically inadequate. Conversely, a learned predictor cannot guarantee logical consistency solely through high predictive accuracy.

KEMCI therefore distinguishes commonality, equivalence, overlap, conflict and complementarity at both the functional and output levels. Context-sensitive consistency management also provides a basis for comparing alternative claims generated by a single LLM-based function: incompatible assertions require examination of their assumptions, while alternative hypotheses need not be rejected merely because only one can ultimately be correct. Such output-level comparisons can reveal a need to revise a reusable function, but one disagreement alone cannot establish functional equivalence or a persistent conflict. A shared input or similar output is insufficient evidence for consolidation: two functions may coincide under some conditions yet diverge under others. For example, knowledge of nested iteration and knowledge of multidimensional data organization may both be applicable to a program, but describe different properties. The appropriate response is to preserve their complementary functions and refine their activation conditions when necessary. For genuinely conflicting predictions concerning the same property, additional evidence may reveal a distinguishing condition. A previously learned relationship can itself become the object of further learning when new experience invalidates it. This differs from exclusively updating model parameters or maintaining asserted relations, while drawing on both incremental concept formation and context-sensitive consistency management. Candidate changes require empirical validation; limited evidence cannot establish unrestricted functional equivalence, and statistical alternatives may be equally effective in structured environments.

\subsection{Multi-aspect Cognitive Integration and Contextual Recall}

Multimodal learning studies how complementary sources of information can improve representation and prediction, including the challenges of alignment, fusion and co-learning~\cite{baltrusaitis2019multimodal}. In robotics, active perception additionally considers how an agent can obtain informative observations by changing its sensing behavior, rather than passively accepting a fixed input~\cite{bajcsy2018active}. These approaches are relevant because an object may be identifiable from its visual appearance but still require information about its material, weight or physical state before a task can be completed. Integrating complementary information can address ambiguities that repeated observations of a single property cannot resolve. However, sensory modalities and semantic aspects are not identical: different aspects can arise from the same sensor, an internal prediction or a remembered event. Fusion of a prescribed set of sensor representations is therefore only one realization of the more general problem of selecting and integrating acquired knowledge functions.

Active feature acquisition (AFA) is particularly close to the selective activation mechanism of KEMCI. Li and Oliva learn generative surrogate models to estimate the value of unobserved features and guide sequential information acquisition~\cite{li2021active}. A recent survey describes model-based, model-free and hybrid acquisition strategies within a common sequential decision-making formulation~\cite{aronsson2026survey}. These methods account for the fact that the usefulness of a feature depends on observations already obtained, and can balance prediction quality against acquisition cost. Accordingly, using expected information gain for dynamic selection is not itself a new principle. The distinction in KEMCI concerns the entities being selected and their role in cognition: an SFU may execute a learned prediction, recall an association or suggest an evidence source, and its output can inform the activation of other SFUs. Moreover, identifying an event correctly does not necessarily resolve all the information required by a task. Complementary units may remain useful for corroborating the identification or recovering missing task attributes. The probabilistic-map implementation of KEMCI is a restricted instance of sequential information acquisition; its evaluation does not establish superiority over the broader class of AFA algorithms.

Episodic memory research addresses the reuse of past experiences through contextual cues. In the Soar cognitive architecture, Gorski and Laird investigate learning when to access episodic memory and how to construct conjunctive retrieval cues~\cite{gorski2011episodic}. Mohan et al. develop a neural episodic-memory framework for a cumulatively learning humanoid, in which past experiences can be reconstructed from current contexts and recombined to support new behavior~\cite{mohan2014episodic}. More recently, HippoRAG exploits a knowledge graph and associative traversal to support the retrieval of interconnected information for LLMs~\cite{gutierrez2024hipporag}. These approaches demonstrate that recall need not depend on a single original cue and that related experiences can support further reasoning. The remaining concern addressed here is not simply whether a relevant episode or document can be retrieved, but how the robot should progressively invoke complementary learned functions to establish an evidence-supported interpretation when several episodes share the same cue or initial observations are unreliable.

KEMCI brings these ideas together by separating the persistent library of SFUs and their relationships from the evolving cognition of a particular issue. Different contextual factors may activate different SFUs and lead to the same historical event. The outputs of subsequent units can corroborate a current judgment, supplement a task-relevant attribute or correct an erroneous interpretation. For instance, an initially recalled transaction date can be checked against knowledge of the purchased object, associated activity and payment records, even if the initial date is correct. The objective is thus both reliable recognition and sufficiently complete task-relevant cognition, not simply retrieval or repeated classification. The proposed mechanisms connect the evolution of reusable knowledge with its multi-aspect application; this connection is the main focus of KEMCI. The present evaluation isolates the two mechanisms in controlled simulations, rather than demonstrating a complete physical-robot learning loop or claiming that existing multimodal, episodic-memory or active-acquisition methods cannot realize similar behavior.

\section{Knowledge Evolution and Multi-aspect Cognitive Integration}
\label{sec:model}
We propose \emph{Knowledge Evolution and Multi-aspect Cognitive Integration} (KEMCI), a framework for an autonomous robot to progressively acquire and evolve reusable functional knowledge through experience in complex environments and to integrate different aspects of that knowledge when addressing an encountered issue. Rather than assuming that all functional knowledge is available in advance, KEMCI considers a growing knowledge library whose units and relationships are refined as new observations and outputs become available. Two problems motivate the framework. First, reusable functional knowledge may exhibit shared properties, duplicate functionality, overlapping applicability, or conflicting judgments. Related or conflicting outputs may also arise from the same processing mechanism, including a large language model (LLM), rather than only from separate models. Such relationships need to be discovered and revised as experience accumulates. Second, a real-world object or event generally involves multiple factors. A correct judgment about one factor may be insufficient to understand the object or complete a task, while other factors can provide complementary information, corroborate an existing judgment, or reveal an error. Moreover, different factors encountered at different times may evoke knowledge about the same past event.

KEMCI addresses these problems through two interconnected processes: evolution of relationships among functional knowledge units and their outputs, and multi-aspect knowledge activation and cognitive integration. The first process comprises commonality-driven abstraction, redundancy consolidation, differentiation of overlapping and conflicting knowledge, and experience-based correction. An LLM can guide knowledge formation and relationship discovery or directly execute a reusable function. Learned small models, explicit semantic mappings and statistical procedures are other representative realizations. During application, the robot progressively selects and integrates relevant knowledge according to its current understanding and information needs. Difficulties encountered in this process can motivate further learning and reorganization of the knowledge library. The objective is not merely to increase the number of models, but to improve the robot's ability to construct a complete, coherent and evidence-supported understanding for the task at hand.

\subsection{Semantic Functional Units and Knowledge Representation}
\label{subsec:seci_units}

The framework is concerned with reusable functional knowledge rather than a particular model size or computational architecture. An \emph{input--output mapping} denotes an executable semantic relationship from environmental observations, contextual information or internal cognitive states to one or more outputs, such as judgments, recalled experiences, thinking subjects or investigation methods. Small models, explicit associations, conditional rules, empirical probability mappings and LLM-based processing mechanisms are representative realizations. A small model is itself a mapping in the mathematical sense; these realizations are not mutually exclusive categories. In particular, an LLM may generate several interpretations or proposals for the same input, either in a single response or across multiple invocations. Its role is therefore not restricted to constructing or training other knowledge units. A reusable LLM-based function may specify a semantic purpose, input context and processing instruction without requiring a newly trained model for each function.

We call a reusable function with a specified semantic purpose a \emph{semantic functional unit} (SFU). A unit and its output are represented as
\begin{equation}
 \begin{aligned}
 u_i&=(f_i,a_i,d_i,H_i),\\
 \mathcal{Y}_i&=f_i(\phi_i(x),c;\xi_i)
             =\{y_{i,1},\ldots,y_{i,k_i}\},
 \end{aligned}
 \label{eq:seci_unit}
\end{equation}
where $f_i$ is the executable function, $a_i$ specifies its applicability conditions, $d_i$ describes its semantic inputs, outputs and purpose, and $H_i$ refers to supporting experiences, counterexamples and validation results. The input representation $\phi_i(x)$ encodes observations or internally generated information, $c$ denotes the relevant context, and $\xi_i$ represents optional stochastic variation, including sampling in an LLM. The output collection $\mathcal{Y}_i$ may contain a single deterministic prediction, a probability distribution (as one structured output), several candidate interpretations, or proposals for obtaining further evidence. Deterministic single-output functions are special cases with $k_i=1$ and no stochastic variation. Different SFUs may share the same underlying LLM while serving distinct semantic purposes; conversely, multiple outputs need not be interpreted as multiple distinct SFUs. A generated claim is not automatically validated reusable knowledge.

A semantic mapping is reusable beyond the particular experience from which it was learned. For example, a mapping from the need to verify a payment date to an appropriate transaction-record query can be applied to different payment inquiries, provided that its applicability conditions are satisfied. A probability mapping learned from historical observations can instead express how reliably a particular aspect identifies a past event. These mappings are distinct from the raw historical records on which they may operate. An observed association is not automatically a general rule: it must be assessed with respect to its functional meaning and the conditions under which it holds.

The robot initially has a limited library of SFUs, which can grow progressively through successive experiences rather than being fully specified at initialization. When encountering an inadequately covered situation, it can attempt to apply existing units, collect additional evidence, or learn a new mapping. The LLM may identify useful input factors, propose an implementation, guide the construction of training material or directly generate candidate outputs for a reusable processing function. Statistical analysis and conventional learning methods can also be used when they are sufficient. New or modified units are evaluated using relevant supporting cases, counterexamples and independent validation observations before routine application. Thus, the LLM need not perform every prediction, and the formation of a new unit does not require replacing all previously acquired knowledge.

The accumulated units constitute a functional knowledge graph
\begin{equation}
 \mathcal{G}_t=(\mathcal{U}_t,\mathcal{R}_t),
 \label{eq:seci_graph}
\end{equation}
where $\mathcal{U}_t$ contains the SFUs available at time $t$, and $\mathcal{R}_t$ represents their typed relationships, including abstraction, equivalence, overlap, conflict, complementarity and potential activation. A unit can belong to multiple abstractions or participate in several relationships. The graph describes reusable functional knowledge, rather than the current beliefs about one particular event. It evolves as experience reveals new shared properties, distinctions or inadequacies. Two levels of semantic relationships are distinguished:
\begin{equation}
 \begin{aligned}
 R_U(u_i,u_j\mid c)&,\\
 R_Y(y_{i,k},y_{j,l}\mid c)&,
 \end{aligned}
 \label{eq:kemci_relation_levels}
\end{equation}
where $R_U$ describes relationships between distinct reusable units and $R_Y$ describes relationships between concrete outputs under comparable contextual conditions. Both may express commonality, equivalence, overlap, conflict or complementarity, as appropriate to their semantic scope. In $R_Y$, $i=j$ is allowed for distinct output occurrences, so comparisons can involve multiple outputs generated by a single unit, including outputs from different invocations. Unit-level relations are maintained in $\mathcal{R}_t$, whereas output-level relations are recorded with the current issue and relevant supporting experience. A recurring, empirically validated output relationship may motivate a persistent unit-level relation or a revision of the unit itself; a single coincident or contradictory output does not suffice to establish one.

\subsection{Commonality-Driven Abstraction and Structural Reorganization}
\label{subsec:seci_abstraction}

\paragraph{Commonality and abstraction.}
Independently acquired units may share a functional property even if their local inputs or implementations differ. For example, mappings concerning \texttt{for}--\texttt{for}, \texttt{for}--\texttt{while} and \texttt{while}--\texttt{for} structures in C programming share the property that one iterative process is executed inside another. The robot can identify this commonality from their descriptions, application results and supporting experiences. It can then construct a higher-level executable unit for nested iteration, rather than merely assigning the original units a common name. Such a unit may recognize previously unseen syntactic forms that satisfy the defining property.

Commonality-driven abstraction can also begin with multiple outputs of one SFU, including LLM-generated interpretations or proposals. For example, several proposed ways of verifying a payment may share the principle of consulting an independently recorded transaction. The robot can formulate this shared principle as a candidate reusable mapping, while retaining the distinctions between the original proposals. A common property of generated outputs is initially a hypothesis, not evidence that their claims are true or that their generating functions are equivalent.

A candidate abstraction specifies the shared property, its applicability conditions and the distinctions that remain specific to its constituent units. It is assessed using supporting observations, counterexamples and validation cases outside the individual learning batches. The objective is to extend the applicability of the shared knowledge without incorrectly treating distinct functions as equivalent. Specialized units are retained when they continue to provide useful capabilities.

\paragraph{Structural reorganization.}
Knowledge relationships established from limited experience may later prove incorrect. For example, a unit concerning two-dimensional arrays may initially be grouped with iteration because the observed programs frequently use nested loops to access arrays. New observations of arrays used without loops may reveal that its primary abstraction concerns data organization. The robot can remove the incorrect abstraction relation, assign the unit to a more appropriate group and preserve a valid complementary relation with iteration. This change need not alter the unit's internal function. A newly formed abstraction may similarly motivate reconsideration of previously acquired units, rather than only the classification of newly encountered ones.

\paragraph{Redundancy consolidation.}
Separate learning episodes may produce units with equivalent semantic purposes and compatible applicability conditions. For example, differently worded payment-date inquiries may evoke the same transaction-record retrieval function. Such units can be consolidated when their functions remain equivalent across relevant inputs, including cases that might distinguish them. Agreement on a few outputs or similarity between descriptions is insufficient to establish equivalence. Redundant claims within one response may be consolidated in the current cognition while retaining their provenance, without merging or replacing an entire SFU. If a consolidated unit preserves the validated capabilities of its predecessors, it can replace their redundant routine implementations while the historical evidence and original versions remain recoverable. This distinguishes redundancy reduction from abstraction: abstraction extracts a common property of potentially different functions, whereas consolidation removes unnecessary duplication of a function.

\subsection{Conflict-Driven Differentiation and Knowledge Correction}
\label{subsec:seci_differentiation}

\paragraph{Differentiation of overlapping and conflicting knowledge.}
Differentiation addresses overlapping knowledge as well as genuine conflict. Conflict can motivate the search for distinguishing conditions, while the discovered contextual conditions specify where each differentiated claim or function is applicable. Overlap among SFUs is not necessarily a defect. Several units may correctly respond to the same situation because they describe different aspects of it. A problem arises when their applicability conditions are too broad, when incompatible claims concern the same aspect under the same conditions, or when an apparent equivalence conceals a functional distinction. KEMCI investigates such cases to determine whether the units should coexist, be differentiated, or be corrected. The same distinction applies to several outputs from one unit: they may describe different aspects, repeat a claim, express alternative hypotheses, or assert incompatible conclusions.

Consider two mappings for a two-dimensional operation: one concerns nested iteration, and the other concerns arrays. A request concerning rows and columns may refer to repeated execution, data organization, or both. By examining cases of incorrect activation, the robot may identify additional factors that distinguish these functions and refine the mappings as follows:
\begin{equation}
 \begin{aligned}
 f'_A &: (x_{\mathrm{2D}},x_{\mathrm{exec}})
           \mapsto y_{\mathrm{loop}},\\
 f'_B &: (x_{\mathrm{2D}},x_{\mathrm{store}})
           \mapsto y_{\mathrm{array}}.
 \end{aligned}
 \label{eq:seci_differentiation}
\end{equation}
Here $x_{\mathrm{2D}}$ is the common two-dimensional property, while $x_{\mathrm{exec}}$ and $x_{\mathrm{store}}$ distinguish the requirements of repeated execution and structured data storage. Both units can remain applicable when both requirements hold. If the distinguishing information is missing, the robot retains provisional alternatives or acquires further evidence rather than forcing an exclusive choice.

For example, an LLM-based function asked to identify the purpose of a USB interface may generate the hypotheses of charging and data transfer. These functions may coexist, and their simultaneous suggestion is not a contradiction. However, the assertions that the same interface supports only charging and that it supports data transfer are incompatible if they refer to the same interface, operating mode and time. The robot can preserve both as provisional alternatives, compare their scope and evidence, and consult complementary knowledge or seek an observation that discriminates between them. Repeated evidence of a contextual distinction may motivate a refined input condition or a change in the LLM-based processing instruction, rather than retraining a small model. This example illustrates the general output-level mechanism, not an additional experimental result.

A newly discovered distinguishing factor need not have been included in the original input representation. The robot can examine earlier observations, obtain new measurements and extend or revise the input features and applicability conditions. Depending on the unit, this may entail retraining a model, refining an explicit mapping or an LLM-based processing instruction, or modifying a relationship in $\mathcal{G}_t$. Candidate changes are evaluated on previously successful cases as well as cases motivating the change.

\paragraph{Correction and further evolution of learned relationships.}
An incorrect result may arise from insufficient training, an inadequate input representation, an inappropriate activation condition or an incorrect relationship among otherwise useful units. The robot analyzes the activation, output and subsequent feedback before deciding whether to correct a particular judgment, revise the underlying function or modify its relationships with other units. The LLM can propose plausible causes and relevant factors, while empirical testing determines whether a proposed revision should be adopted. A hypothesis that cannot yet be resolved can be retained with supporting and contradicting evidence and the information needed for further evaluation.

An acquired relationship is itself reusable knowledge and may also require refinement. Suppose two models $f_A$ and $f_B$ make different predictions and a learned applicability rule $r(z)$ uses a factor $z$ to distinguish when each should be selected. Later observations may reveal cases in which the rule fails even though the individual models remain useful. The robot can search for another relevant factor $w$ and evaluate a refined rule
\begin{equation}
 r(z)\longrightarrow r'(z,w),\qquad
 \widehat y=f_{r'(z,w)}(x),
 \label{eq:seci_relation_refinement}
\end{equation}
where the rule returns the index of the applicable unit in this model-selection example. The additional factor is not assumed to be known in advance. The revised rule is assessed against both the original and newly encountered conditions to determine whether it expands the valid application range rather than merely reversing an earlier choice. Thus commonality-driven abstraction, redundancy consolidation, differentiation and experience-based correction can operate on knowledge relationships as well as on individual units and their outputs. Corrections to particular outputs remain local unless accumulated evidence justifies a validated revision of the reusable knowledge. This is a special case of relationship evolution; complementary SFUs that provide different necessary aspects of an issue need not be reduced to a single selected model.

\subsection{Multi-aspect Knowledge Activation and Contextual Recall}
\label{subsec:seci_activation}

\paragraph{Complementary activation in continuous situations.}
An encountered issue is not necessarily a fully specified input to one predictor. A real-world event may involve time, location, participants, actions and related objects, and the relevant factors need not become available simultaneously. Recognizing one aspect correctly does not imply that the other aspects needed to solve the issue have been recognized. KEMCI therefore allows the result of one SFU to motivate the activation of another SFU, even when the first result is not erroneous.

Let $q$ denote an ongoing issue, $E_t$ the available environmental information, $I_t$ newly available internal information, and $C_{t-1}^{q}$ the current issue-specific cognitive state. The candidate activation set is
\begin{equation}
 \mathcal{A}_t^q=\{u_i\in\mathcal{U}_t\mid
 a_i(E_t,I_t,C_{t-1}^q)=1\},
 \label{eq:seci_activation}
\end{equation}
where $a_i=1$ indicates that the unit is relevant and its activation requirements are sufficiently satisfied. A candidate can be triggered by a new environmental cue, an internally recalled association, a previous output, an unresolved information need or a contradiction. Units requiring unavailable evidence may be deferred, or their activation may initiate an appropriate investigation. The candidate set can change as the issue develops. In the general framework, semantic descriptions and discovered knowledge relationships help identify these candidates; in a finite library of observation mappings, the available aspect interfaces can directly specify them.

\paragraph{Different cues to the same event.}
A past event can be represented through several aspects, and a later cue need not reproduce the original situation in its entirety. For example, a reimbursement event may be associated with a date, a purchased device, a project and a payment record. A later encounter with the device may activate a mapping relevant to that event, whereas a discussion of the project or a payment notification may activate other mappings. Each cue can evoke a provisional set of candidate events; subsequent SFUs can narrow these candidates, verify an association or supply missing information. Thus the same event may be approached through different sequences of knowledge activation. A shared date or device alone does not guarantee correct recall, since different events may share that property. The subsequent integration of other aspects is essential in such cases.

\paragraph{Targeted selection of further aspects.}
Activating every unit is not necessary, and repeatedly activating the same unit may provide little additional information if the remaining ambiguity concerns other aspects. To make selection explicit, consider the probabilistic realization of KEMCI for recognizing a historical event $h$ from a finite archive $\mathcal{H}$. Let $p_t(h)$ represent the current probability of each candidate event. Each aspect-specific map supplies a learned likelihood $L_i(o\mid h,c_i)$ for an observation $o$, where $c_i$ denotes the available observation-quality information. The map is learned from previous calibration experiences rather than the hidden target of the current issue.

The expected information supplied by an available unit is
\begin{equation}
 \begin{aligned}
 J_i(p_t)&=\mathsf{H}(p_t)
 -\sum_o P_i(o\mid p_t,c_i)\,\mathsf{H}(p_t^{i,o}),\\
 i^* &\in\arg\max_{i:\,u_i\in\mathcal{A}_{t+1}^q} J_i(p_t),
 \end{aligned}
 \label{eq:seci_information_selection}
\end{equation}
where $\mathsf{H}(p)=-\sum_h p(h)\log p(h)$ is entropy, $P_i(o\mid p_t,c_i)=\sum_h p_t(h)L_i(o\mid h,c_i)$ is the predictive observation probability, and $p_t^{i,o}$ is the posterior that would result from observing $o$. The actual observation is not used to score the candidate before invocation. This criterion selects an aspect according to its ability to distinguish the currently plausible events, rather than according to a fixed order or a random choice. Equation~\eqref{eq:seci_information_selection} is the specific equal-invocation-budget realization used in the multi-aspect experiment, rather than a requirement that every semantic or neural SFU provide a categorical likelihood.

Selection is repeated after updating the current understanding. Consequently, a unit that was valuable at an earlier step may become less informative after other evidence is obtained, while a previously neglected aspect may become important. Repeated invocation of the same unit is permitted when a fresh observation of that aspect is expected to reduce uncertainty. The mechanism does not require maximization of the number of distinct units invoked. In a general task, relevance to missing task information may also guide activation; the evaluated probability-map implementation specifically maximizes information about event identity. Execution is constrained by the available observation opportunities and resource budget, so unresolved issues can remain provisional.

\subsection{Progressive Cognitive Integration and Task-oriented Application}
\label{subsec:seci_integration}

\paragraph{Integrating judgments from different aspects.}
The long-term knowledge graph $\mathcal{G}_t$ organizes reusable units and their relationships, whereas an issue-specific cognitive state $C_t^q=(\mathcal{B}_t^q,\mathcal{L}_t^q)$ records the judgments and unresolved aspects of a particular issue and the relationships among them. A judgment is associated with its subject, semantic aspect, temporal scope, originating unit and evidence. The relationships in $\mathcal{L}_t^q$ can express support, complementarity, dependency or contradiction. Outputs need not originate from distinct units or be identical to be integrated: a date judgment and a project judgment may jointly identify the same event while providing distinct information. The robot retains the scope, provenance and status of each claim (e.g., provisional hypothesis or evidence-supported judgment). Output-level relationships from Eq.~\eqref{eq:kemci_relation_levels} inform the integration: equivalent claims can be consolidated, complementary claims combined, and incompatible claims examined against distinguishing evidence. Alternative hypotheses are not treated as established facts, and repeated generation by the same LLM is not independent corroboration.

If $O_{t+1}^q$ denotes the outputs obtained through the selected SFUs, the general update is
\begin{equation}
 C_{t+1}^q=\Psi(C_t^q,O_{t+1}^q,E_{t+1},I_{t+1}),
 \label{eq:seci_integration}
\end{equation}
where $\Psi$ associates new outputs with the relevant issue and incorporates them as evidence for existing or new judgments. The resulting cognitive state is subsequently available to the activation mechanism in Eq.~\eqref{eq:seci_activation}. Activation and integration therefore form a feedback process, rather than a fixed sequence of independent predictions. In the general framework the integration can employ semantic reasoning when simple statistical fusion is inadequate, including the comparison of multiple semantic outputs from an LLM-based SFU. This general operation is not restricted to probability fusion or to choosing one output as the winner. In the historical-event realization, shared event identity supplies the explicit link among aspect-specific observations.

\paragraph{Probability-map realization.}
Let $x_i(h)$ be the archived attribute value of event $h$ for aspect $i$. From historical observations, the robot estimates a conditional mapping
\begin{equation}
 L_i(o\mid h,c)=
 \frac{N_i(c,x_i(h),o)+\alpha}
 {\sum_{v\in\mathcal{V}_i}[N_i(c,x_i(h),v)+\alpha]},
 \label{eq:seci_likelihood}
\end{equation}
where $N_i(c,x,o)$ counts observations $o$ associated with known attribute value $x$ at quality class $c$, $\mathcal{V}_i$ is the observation-value set for aspect $i$, and $\alpha>0$ is a smoothing constant. Given a new observation $o_{t+1}$ from the selected aspect $i^*$, the evidence is integrated by
\begin{equation}
 p_{t+1}(h)=
 \frac{p_t(h)L_{i^*}(o_{t+1}\mid h,c_{i^*})}
 {\sum_{h'\in\mathcal{H}}p_t(h')L_{i^*}(o_{t+1}\mid h',c_{i^*})}.
 \label{eq:seci_bayes}
\end{equation}
The initial cue is assimilated in the same manner, starting from a uniform prior in the experiment. Successive updates retain the evidence contributed by previous aspects. This realization assumes conditionally independent fresh observations given the event and quality classes, as in the controlled simulator. Repeated or correlated reports of the same evidence in a general environment should not be treated as independent confirmations without justification.

There are three complementary effects of this integration. \emph{Corroboration} occurs when new evidence supports an existing interpretation, increasing its evidential support even if the predicted event does not change. \emph{Supplementation} occurs when knowledge from other aspects provides information that was previously missing or ambiguous. \emph{Correction} occurs when evidence favors another interpretation over the earlier prediction. None of these effects is guaranteed merely by invoking more units; evidence can also be noisy or inconsistent. The robot should retain alternatives or uncertainty when the available support is insufficient.

For example, a robot may initially associate a device with a particular reimbursement event. Even if this association is correct, the device alone may not distinguish it from other purchases. A project association and a date observation can corroborate the tentative event, and a payment record can provide additional requested information or contradict the earlier date. If the date is incompatible with a verified activity timeline, other relevant units may be invoked to investigate the discrepancy. The initially correct case and the initially incorrect case both benefit from considering complementary aspects. The order of these investigations depends on the evidence, and another later contextual cue can initiate a different path to the same event.

\paragraph{From recognition to task completion.}
The objective of cognition is to support the current task, not simply to obtain a correct prediction from one unit. In the probability-map realization, the recognized event and requested attributes are estimated by
\begin{equation}
 \begin{aligned}
 \widehat h_t&\in\arg\max_{h\in\mathcal{H}}p_t(h),\\
 \widehat x_{j,t}&\in\arg\max_{v\in\mathcal{V}_j}
             \sum_{h:x_j(h)=v}p_t(h),\qquad j\in\mathcal{D}_q,
 \end{aligned}
 \label{eq:seci_task_output}
\end{equation}
where $\mathcal{D}_q$ denotes the aspects requested by the current task. The event and the attributes are inferred from the same evidence state; the marginal attribute estimates need not simply be copied from the maximum-posterior event. In the controlled recognition task, success requires the correct event and all requested attribute values to be correct, irrespective of which SFUs were invoked. Correctness is determined by independent evaluation, not by the robot's confidence. In the general framework, a coherent understanding with adequate task-relevant coverage can support further decisions or actions, while missing critical information can motivate additional investigation. The proposed representation does not guarantee that a correct event prediction alone is sufficient for action, nor does it equate simulated information-task completion with physical execution.

\paragraph{Application-driven knowledge evolution.}
During application, persistent ambiguity, repeated inappropriate activation or recurrent contradictions may reveal deficiencies in the underlying knowledge library. The experiences and activation trajectories can be retained for subsequent analysis. A recurring inability to distinguish two events may motivate a new aspect-specific unit; repeated activation of equivalent functions may motivate consolidation; and repeated conflicting judgments may motivate differentiation or revision of an existing applicability relation. The robot can use the mechanisms in Sections~\ref{subsec:seci_abstraction} and~\ref{subsec:seci_differentiation} to propose and validate these changes. Correcting an individual event belief does not by itself establish a need to modify a general mapping. Recurring contradictions between outputs of the same SFU may instead motivate a revised context representation, applicability condition or execution procedure, subject to validation.

The validated knowledge can subsequently be reused when other issues arise. In this way, evolution of functional knowledge and multi-aspect cognitive integration are complementary: the former develops a more useful library, and the latter applies that library to construct better-supported understanding from diverse cues. Their feedback connection describes the intended autonomous architecture. The verification evaluates these two mechanisms separately: relationship learning and revision in the first experimental group, and targeted activation and integration using a shared, fixed learned map library in the second. The latter therefore isolates the effect of knowledge application rather than assuming that new units must be generated during every recall episode.

\section{Verification}
\label{sec:verification}

The verification addresses two hypotheses of the proposed framework. First, reusable semantic functional units (SFUs) need to be related, consolidated, differentiated and corrected as experience accumulates. The experiments use small models and learned input--output mappings as representative realizations of the general framework. Second, the robot can improve its understanding of a situation by activating complementary SFUs from different aspects; the resulting knowledge can corroborate a current belief, supply missing information, or correct a mistaken belief. The same historical event should also be recognizable through different contextual cues. Rather than requiring one implementation to outperform every alternative, the experiments isolate the mechanisms underlying these two hypotheses.

\subsection{Experimental Environment and Configuration}
\label{subsec:seci_verification_setup}

We simulated an autonomous robot encountering objects, functional requirements and historical events. The environment provides observations and measured feedback, whereas the rules that generate the feedback are reserved for evaluation. The experiments are organized into two groups. In the first group, the robot develops and maintains a library of independently acquired SFUs. Three controlled subtests examine shared functional properties, equivalent and overlapping mappings, and the correction of initially inadequate predictors. A further sequential subtest examines whether an acquired relationship between SFUs can itself be refined when new experience reveals counterexamples. In the second group, the robot uses a previously acquired library of aspect-specific mappings to recognize a historical event and answer a multi-field task, with incomplete or noisy observations. All tests are simulations; no physical robot execution is claimed. Percentage-point differences are calculated from unrounded values and may differ slightly from differences between displayed rounded values.

The knowledge-evolution subtests use binary feature vectors with randomly positioned relevant factors and measured labels. Initially limited or biased observations create incomplete knowledge. Subsequent batches provide independently sampled feedback; a fixed validation set is used to assess candidate changes, and evaluation samples are not supplied to the learning procedure. For the semantic overlap subtest, textual expressions and contextual attributes represent transaction-related requests; the test expressions use a separate lexical set. The executable SFUs are multilayer perceptrons (MLPs) with hidden widths 128 and 64, GELU activations and layer normalization after the first hidden layer. They are optimized using AdamW (learning rate 0.003, weight decay $10^{-4}$, batch size 64). The semantic mappings use character-level TF--IDF, one-hot contextual fields and logistic regression ($C=8$, class balancing). DeepSeek-v4-flash proposes candidate relations and useful features in the LLM-guided variants; the small models or mappings, not the LLM, execute routine predictions. Statistical alternatives use mutual information (MI), joint MI, or empirical validation. The configuration in Table~\ref{tab:seci_early_setup} is shared within each subtest. These early subtests are single-seed pilot studies, so their results illustrate mechanism behavior rather than statistical robustness.

\begin{table}[t]
\centering\small
\caption{Configuration of the early knowledge-evolution subtests. Training size is the initial or additional batch size; validation and test sizes count input instances, not individual output labels.}
\label{tab:seci_early_setup}
\begin{tabular}{lrrrr}
\toprule
Subtest & Batch & Updates & Validation & Test \\
\midrule
Commonality & 160 & 2 & 320 & 640 \\
Overlap & 160 & 2 & 160 & 320 \\
Correction & 160 & 2 & 160 & 320 \\
\bottomrule
\end{tabular}
\end{table}
The early subtests use 16 observable binary factors and 60 training epochs (seed 0). The lexical overlap subtest additionally evaluates 320 independent text instances. The higher-order relation subtest uses a separate multi-seed configuration described below. We retain the earlier controlled implementations for the first group and the later multi-aspect implementation for the second group; these are mechanism-specific evaluations, not a single end-to-end run of a common executable system.

\subsection{Experiment I: Evolution of Relationships among Knowledge Units}
\label{subsec:seci_verification_evolution}

\paragraph{Commonality-driven abstraction and reorganization.}
The purpose of this subtest is to determine whether independently learned functions sharing a measured effect can be abstracted into an executable higher-level SFU, and whether an incorrect earlier grouping can be corrected. The simulated robot encounters several local types. Two of them produce the same functional effect under a shared combination of observable factors, while another produces a different effect. An initially incorrect group contains one genuine member and a distractor. A combination of subtype-defining factors is withheld from training and validation, allowing evaluation of whether the higher-level SFU recognizes an unseen subtype with the shared effect. The robot receives local observations and encoded measured effects, rather than the evaluator's correct group membership. It proposes candidate common features and group members and validates the proposed effect predictor on held-out observations of known types.

IndependentUnits maintains independent local predictors without a new abstraction or corrected grouping. NoAbstraction permits reorganization but does not deploy an abstract predictor; NoReorganization retains the original group while permitting abstraction. JointMI searches pairs of observed factors through joint mutual information and uses observed common-effect statistics to propose groups. Full denotes the proposed mechanism. Overall accuracy measures the fraction of correct local and family predictions, unseen-family accuracy is restricted to the withheld subtype, unseen positive recall measures the recognition of true family members within that subtype, and relation F1 measures the agreement of group-membership links with the evaluator's reference links.

\begin{table}[t]
\centering\small
\caption{Abstraction and reorganization results. Accuracies and recall are percentages; relation F1 is on the unit interval.}
\label{tab:seci_abstraction}
\resizebox{\columnwidth}{!}{%
\begin{tabular}{lrrrr}
\toprule
Method & Overall & Unseen acc. & Unseen recall & Rel. F1 \\
\midrule
IndependentUnits & 83.98 & 18.87 & 0.00 & 0.50 \\
JointMI & 91.88 & 100.00 & 100.00 & 1.00 \\
NoAbstraction & 92.07 & 76.10 & 0.00 & 1.00 \\
NoReorganization & 94.84 & 100.00 & 100.00 & 0.50 \\
Full (ours) & 94.84 & 100.00 & 100.00 & 1.00 \\
\bottomrule
\end{tabular}}
\end{table}

As shown in Table~\ref{tab:seci_abstraction}, Full recognizes 100.00\% of the positive instances of the unseen subtype, whereas NoAbstraction recognizes 0.00\%. This indicates that a group label or the union of local predictors alone is insufficient for recognizing an unseen local form. Full also improves relation F1 from 0.50 for NoReorganization to 1.00, indicating correction of the erroneous grouping. JointMI obtains the same unseen-subtype accuracy and relation F1 as Full, showing that this controlled commonality can also be discovered statistically. The result supports executable abstraction and relation correction, not an exclusive advantage of the LLM.

\paragraph{Consolidation and differentiation of overlapping knowledge.}
The second subtest tests whether the robot can distinguish equivalent functionality from merely overlapping applicability. In the numerical setting, a pair of SFUs produces identical outputs, whereas other SFUs share an input factor but depend on different additional factors. In the semantic setting, two mappings refer to the same transaction-date retrieval function; other mappings concern an approval date, an evidence request or a progress inquiry. Similar wording can trigger different functions, depending on the transaction phase, evidence status and intended information. The task is to predict the applicability of each function, merge genuinely equivalent mappings and retain different mappings when their conditions differ. Multiple functions may be applicable simultaneously. Candidate mergers are validated on held-out examples; similar language or partial output agreement alone does not establish equivalence.

NoDifferentiation retains the restricted initial input representation, NoMerge prohibits consolidation while allowing feature refinement, and MIAdaptive uses feature-selection statistics and empirical output agreement (in the semantic setting, all available context groups). Accuracy is the fraction of correct binary applicability decisions; merge F1 assesses predicted equivalent pairs against the reference pairs. Unit counts measure distinct executable functions after aliasing, rather than the number of output names.

\begin{table}[t]
\centering\small
\caption{Consolidation and differentiation. N and S denote numerical and semantic settings. Accuracies are percentages; F1 is on the unit interval.}
\label{tab:seci_overlap}
\resizebox{\columnwidth}{!}{%
\begin{tabular}{lrrrrrr}
\toprule
Method & N acc. & S acc. & N units & S units & N F1 & S F1 \\
\midrule
MIAdaptive & 100.00 & 100.00 & 3 & 4 & 1.00 & 1.00 \\
NoDifferentiation & 74.14 & 58.25 & 3 & 4 & 1.00 & 1.00 \\
NoMerge & 100.00 & 100.00 & 4 & 5 & 0.00 & 0.00 \\
Full (ours) & 100.00 & 100.00 & 3 & 4 & 1.00 & 1.00 \\
\bottomrule
\end{tabular}}
\end{table}
Table~\ref{tab:seci_overlap} shows that Full improves numerical and semantic applicability accuracy over NoDifferentiation by 25.86 and 41.75 percentage points, respectively. For example, recognizing that a date request refers to approval rather than receipt prevents activation of the transaction-date mapping for the wrong purpose. Comparing Full with NoMerge shows that consolidation reduces the number of numerical and semantic units from 4 to 3 and from 5 to 4, respectively, without a loss in either accuracy. MIAdaptive achieves the same results as Full in this setting. The experiment thus demonstrates the importance of representing distinguishing factors and validating equivalence, without requiring LLM guidance for every such decision.

\paragraph{Correction of erroneous knowledge.}
A related subtest investigates whether prediction errors can motivate changes to the input representation rather than merely further training of the original SFU. An initially correlated proxy factor is made informative in the first training batch. Subsequent observations break this correlation, revealing that different combinations of features determine the measured outcomes. RetrainOnly updates the predictor with the same restricted representation; MIAdaptive selects features using univariate MI, JointMI searches joint feature pairs, and AllFeatures uses all observable features. Error recovery is the fraction of initially incorrect output decisions that become correct after learning; regression is the fraction of initially correct decisions that become incorrect.

\begin{table}[t]
\centering\small
\caption{Correction under a misleading initial feature representation. All values are percentages.}
\label{tab:seci_correction}
\begin{tabular}{lrrrr}
\toprule
Method & Initial acc. & Final acc. & Recovery & Regression \\
\midrule
RetrainOnly & 57.08 & 66.35 & 30.58 & 6.75 \\
MIAdaptive & 57.08 & 83.02 & 75.00 & 10.95 \\
JointMI & 57.08 & 100.00 & 100.00 & 0.00 \\
AllFeatures & 57.08 & 100.00 & 100.00 & 0.00 \\
Full (ours) & 57.08 & 100.00 & 100.00 & 0.00 \\
\bottomrule
\end{tabular}
\end{table}
In Table~\ref{tab:seci_correction}, Full improves from 57.08\% to 100.00\%, whereas RetrainOnly reaches 66.35\%. The 33.65-percentage-point final difference illustrates that additional training alone cannot reliably compensate for missing distinguishing factors. JointMI and AllFeatures also reach 100.00\% in this controlled setting. Consequently, these results establish the value of revising an inadequate knowledge representation, rather than superiority over all feature-selection methods.

\paragraph{Further evolution of acquired relationships.}
The preceding subtests examine relationships among existing SFUs. We additionally investigate whether a newly formed relationship can itself become the subject of further learning. Initially, the robot has only a predictor for object type A; it learns a predictor for type B after encountering B. These predictors have different functional regularities over the visible binary attributes. For subsequently encountered mixed objects, the two predictors can disagree, and their applicability depends on one hidden binary factor. Later, a second factor changes the applicability relationship. Neither factor's identity nor its mapping to the correct predictor is supplied to the robot. It can measure generic sensor handles, retain unresolved observations and update relation candidates as delayed feedback arrives. The ground-truth rule is a controlled conditional reversal, not an unrestricted real-world semantic relationship.

This subtest uses 24 available measurement handles, 320 learning problems per mixed-object stage, 8 mixed-object stages, and at most 2 measurements per problem (5120 training measurements per method). The MLPs are trained for 60 epochs. The feedback-delay parameter is 4; a subset of feedback is delayed beyond its originating stage. Each independent final panel contains 60 cases under an original, mixed or reversed relation. The runs use 3 new random seeds and 21 completed method--seed configurations. Evaluation panels do not update the knowledge library.

KeepHypotheses stores observations without reflective relation discovery; KeepAndReflect uses reflection but rotates exploratory measurements instead of prioritizing informative factors. NoHigherOrder prevents deployment of the second-factor relation. NoPendingMemory discards unresolved observation records at stage boundaries, NoHypothesisPersistence clears candidate relation analysis and investigation preferences while retaining resolved experience, and StatisticalReflection performs the same data-driven relation search without LLM suggestions. These baselines separate the effect of higher-order relation learning from that of reflection and evidence acquisition.

\begin{table}[t]
\centering\small
\caption{Final recognition of independent objects after relation evolution (\%). Means across seeds; the last column averages the three equally sized panels.}
\label{tab:seci_higher}
\resizebox{\columnwidth}{!}{%
\begin{tabular}{lrrrr}
\toprule
Method & Original & Mixed & Reversed & Mean \\
\midrule
KeepHypotheses & 71.11 & 77.22 & 75.56 & 74.63 \\
KeepAndReflect & 100.00 & 93.33 & 79.44 & 90.93 \\
NoHigherOrder & 100.00 & 77.78 & 48.33 & 75.37 \\
NoPendingMemory & 100.00 & 100.00 & 100.00 & 100.00 \\
NoHypothesisPersistence & 100.00 & 100.00 & 100.00 & 100.00 \\
StatisticalReflection & 100.00 & 100.00 & 100.00 & 100.00 \\
Full (ours) & 100.00 & 100.00 & 100.00 & 100.00 \\
\bottomrule
\end{tabular}}
\end{table}
\begin{figure}[t]
\centering
\includegraphics[width=0.94\linewidth]{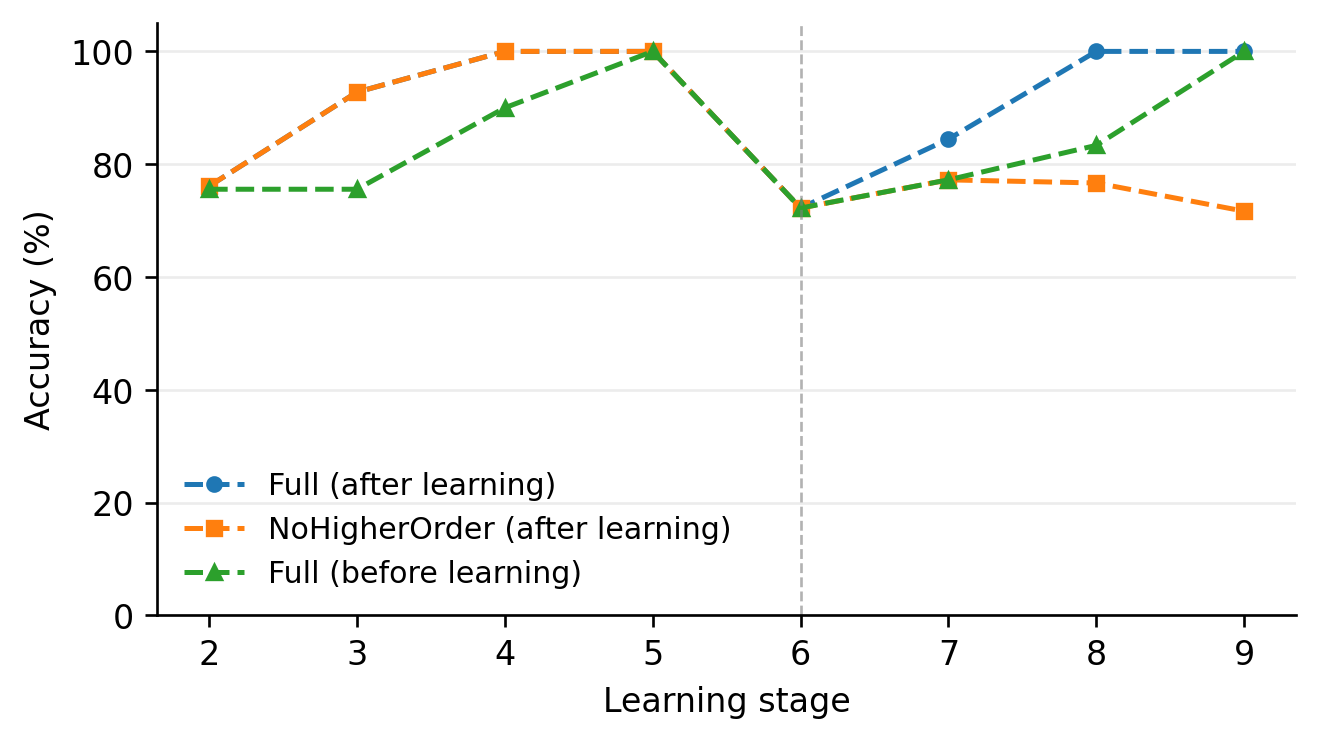}
\caption{Recognition accuracy during learning of an applicability relation and its subsequent refinement. Lines show seed means on separate stage-evaluation panels; the vertical dashed line indicates the start of the changed regime. The before/after panels at a stage are identical for paired evaluation and do not update the learner.}
\label{fig:seci_relation_evolution}
\end{figure}

As shown in Fig.~\ref{fig:seci_relation_evolution}, Full reaches 100.00\% after learning in the last original-regime stage, but decreases to 72.22\% in the first changed-regime stage. After further measurement and validation it recovers to 100.00\% at the later learning stage, demonstrating a process of discovering and resolving insufficiency in an existing knowledge relationship. In the final independent panels (Table~\ref{tab:seci_higher}), Full achieves 100.00\% over 540 predictions per method across the seeds, while NoHigherOrder achieves 75.37\%. In particular, the reversed-regime accuracy increases from 48.33\% to 100.00\%, an improvement of 51.67 percentage points, while original-regime accuracy is preserved. Thus the newly learned conditional relation expands the range of objects that can be recognized rather than simply replacing the original applicability rule with its inverse.

StatisticalReflection, NoPendingMemory and NoHypothesisPersistence also achieve the same final accuracy. The numerical relation is sufficiently structured for a statistical procedure to discover it, and the final test does not establish independent accuracy benefits for every memory component. KeepAndReflect, however, achieves only 79.44\% on the reversed panel, illustrating the potential value of targeted evidence acquisition. The main conclusion of Experiment I is that shared, duplicate, conflicting and inadequate knowledge can be progressively organized and refined using experience, including further learning of previously acquired relations.

\subsection{Experiment II: Multi-aspect Knowledge Activation and Cognitive Integration}
\label{subsec:seci_verification_integration}

\paragraph{Scenario and knowledge acquisition.}
The second experiment tests whether different SFUs can complement each other when the robot addresses the same problem, and whether different cues can trigger recognition of the same past event. Consider a robot that previously participated in reimbursement or purchasing activities and later needs to identify a particular transaction and report requested details. A date, an item of equipment, or a person involved may initially remind it of the activity. However, several transactions may share the same date, equipment or person. Checking the project, vendor, payment method or other aspects can distinguish these events, substantiate a tentative recollection, or supply missing details. Merely repeating a date observation can reduce measurement noise but cannot distinguish events with the same date.

The simulator constructs an archive of 192 events, each with 8 categorical aspects: date, equipment, vendor, location, project, person, amount band and payment method. Events are generated from shared attribute prototypes with independent attribute changes, so different events deliberately share some attributes. Each aspect is implemented as a probability map learned from historical calibration observations, with 12 repeated observations per archived attribute and quality level. The learned conditional probabilities estimate the likelihood of observing a value given a candidate event and the available quality class. These maps are held fixed during evaluation. This implementation uses empirical probability mappings, without LLM inference or neural-network training in Experiment II.

At the beginning of each episode, an initial cue is supplied and the corresponding map is invoked. All methods start with the same uniform event prior and update the same posterior using the acquired observations. A map invocation returns a fresh noisy measurement of the chosen aspect, not the hidden event identifier. The maximum-posterior event is the recognition result; requested attribute values are predicted using the marginal posterior over each aspect. The robot receives the available aspects and their quality classes, but not their unrevealed measurements or the target identity. For a given episode, all methods share the same archive, calibrated maps, available aspects, observation sequences, initial cue and tie-breaking order. The dynamic method scores candidate aspects by expected entropy reduction under its current event posterior, then invokes the highest-scoring available map. Repeated invocations of an aspect are allowed when further measurement remains informative. The common posterior-update procedure combines observations from different aspects as evidence about the same event.

\paragraph{Evaluation conditions and baselines.}
Four situations are considered: Routine, with reliable observations; Ambiguous, with a relatively reliable initial cue but possible overlap among archived events; Noisy, with a low-quality initial cue and variable observation quality; and Incomplete, in which some aspects are unavailable. These are conditions in the synthetic environment, not four separate application domains. For each situation, 60 target-event draws are made, and each draw is evaluated from every possible initial cue. This gives 240 groups and 1920 cue-conditioned episodes per method and configuration. Three seeds and three historical-gap settings (4, 32 and 96) give 45 completed method--seed--gap runs. A gap indexes the number of later archived events: the target is sampled from a bounded age range beginning at that gap. It is not elapsed wall-clock time or an experimentally imposed memory-decay rate. Invocation budgets are 1, 2, 4 and 8, including the initial invocation. Thus the maximum resource allocation is equal for all methods.

RepeatedSameModel repeatedly observes the initial aspect, receiving new samples each time. RandomSelection randomly selects an available unused aspect until the unused set is exhausted. FixedSequential follows a fixed order estimated from the learned library for the initial cue, rather than from the current posterior. FixedQualityAware prioritizes unused aspects using their quality and expected information under a uniform prior, without adapting to the recognized event candidates. Full selects aspects using expected information under the evolving posterior. These comparisons distinguish the benefit of complementary information itself from the additional benefit of choosing which information to acquire.

Recognition accuracy is the fraction of episodes in which the event identifier is correct. Cognitive completeness is the fraction of requested attributes correctly predicted. Task success requires both the correct event and all 3 requested attributes; it does not require that any prescribed set of maps be invoked. All-cue success requires correct recognition from every initial cue in a group of episodes for the same event draw. Error correction is the fraction of initially incorrect event predictions that become correct. Conditional task success measures task completion among episodes with an initially correct event prediction. These metrics are determined by simulator truth, not by the selection policy. Reported values are arithmetic means over the paired seed--gap configurations. For recognition accuracy at the maximum budget, we additionally report the sample standard deviation of the seed-level means after averaging over gaps; repeated cues and event draws are not treated as independent experimental replications.

\begin{figure}[t]
\centering
\includegraphics[width=0.94\linewidth]{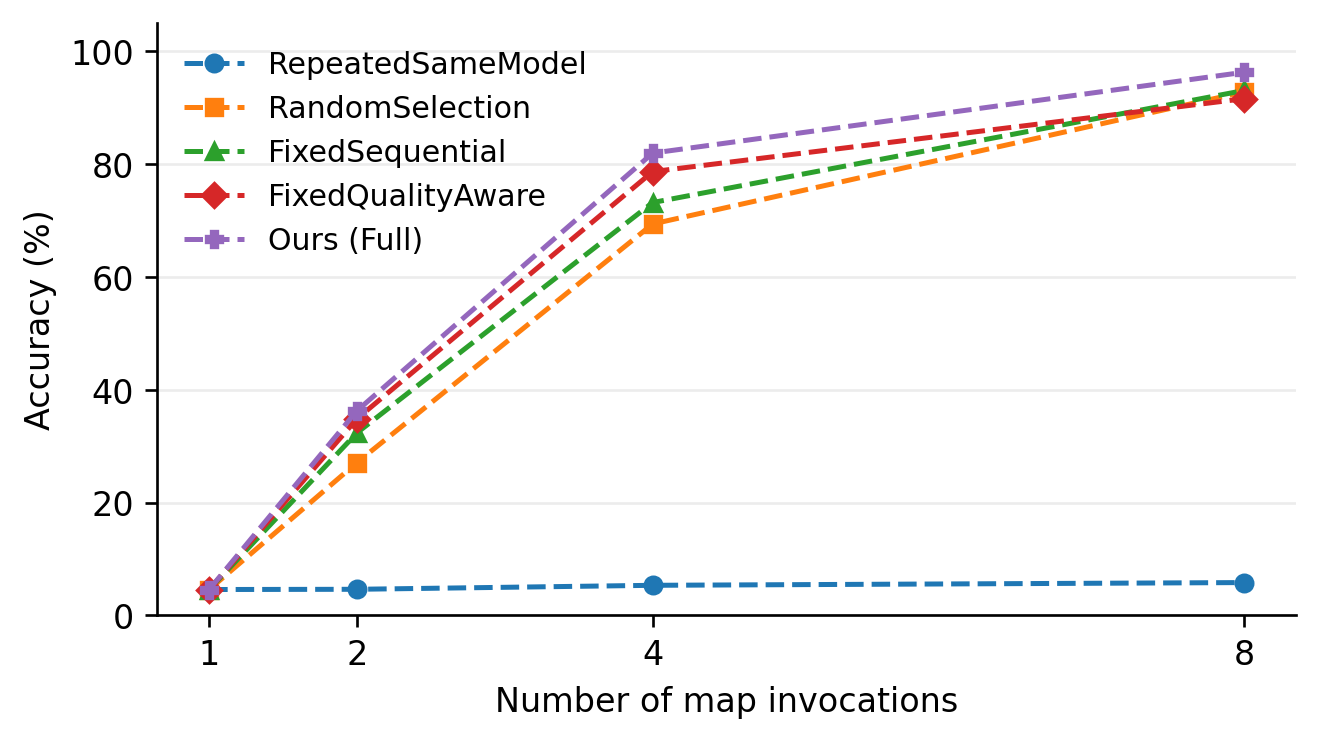}
\caption{Event recognition under equal invocation budgets. Each point is the mean of the paired seed--gap configurations; all policies use the same calibrated maps and evidence-fusion procedure.}
\label{fig:seci_aspect_budget}
\end{figure}

\paragraph{Effect of complementary and targeted activation.}
Figure~\ref{fig:seci_aspect_budget} and Table~\ref{tab:seci_budget} show how recognition changes with invocation budget. All methods start with an identical recognition accuracy of 4.58\%. When repeating only the initial aspect, increasing the budget to 8 yields only 5.81\% accuracy. Random activation of different aspects reaches 92.81\%, an improvement of 87.00 percentage points over repeated single-aspect observation. This large difference reflects the non-identifiability of many events from a single attribute, not a limitation of neural-network capacity. It directly demonstrates the value of complementary observations in a multi-factor environment.

At the intermediate budget, Full reaches 81.97\%, exceeding RandomSelection by 12.57 percentage points and FixedQualityAware by 3.29 percentage points. Thus selection based on the current recognition distribution is useful beyond simply accessing different aspects or preferring high-quality observations. With the maximum budget, Full maintains a 3.24-percentage-point advantage over FixedSequential. This supports dynamically choosing aspects that can discriminate the currently plausible events.

\begin{table}[t]
\centering\small
\caption{Event recognition accuracy (\%) versus invocation budget (including the initial cue). These are the numerical values plotted in Fig.~\ref{fig:seci_aspect_budget}.}
\label{tab:seci_budget}
\begin{tabular}{lrrrr}
\toprule
Method & 1 & 2 & 4 & 8 \\
\midrule
RepeatedSameModel & 4.58 & 4.62 & 5.32 & 5.81 \\
RandomSelection & 4.58 & 27.09 & 69.40 & 92.81 \\
FixedSequential & 4.58 & 32.37 & 73.20 & 93.07 \\
FixedQualityAware & 4.58 & 34.86 & 78.68 & 91.61 \\
Full (ours) & 4.58 & 36.29 & 81.97 & 96.31 \\
\bottomrule
\end{tabular}
\end{table}

\begin{table}[t]
\centering\small
\caption{Final multi-aspect recognition and task completion. Recognition is mean $\pm$ seed-level SD (percentage points); task, completeness and all-cue success are percentages. Distinct counts unique observed aspects.}
\label{tab:seci_final_cognition}
\resizebox{\columnwidth}{!}{%
\begin{tabular}{lrrrrr}
\toprule
Method & Recognition & Task & Complete & All-cue & Distinct \\
\midrule
RepeatedSameModel & 5.81 $\pm$ 0.42 & 0.28 & 29.69 & 0.00 & 1.00 \\
RandomSelection & 92.81 $\pm$ 0.46 & 92.21 & 95.65 & 65.32 & 7.25 \\
FixedSequential & 93.07 $\pm$ 0.42 & 92.56 & 95.91 & 65.19 & 7.25 \\
FixedQualityAware & 91.61 $\pm$ 0.66 & 90.98 & 94.94 & 62.41 & 7.25 \\
Full (ours) & 96.31 $\pm$ 0.52 & 96.02 & 97.87 & 78.66 & 4.83 \\
\bottomrule
\end{tabular}}
\end{table}
Table~\ref{tab:seci_final_cognition} further shows that Full improves task success from 92.56\% for FixedSequential to 96.02\%, an improvement of 3.46 percentage points, and achieves 97.87\% completeness. It uses on average 4.83 distinct aspects compared with 7.25 for FixedSequential, while making the same total number of invocations. The dynamic selection also incurs a scoring cost, so this result does not establish a reduction in overall runtime. In other words, purposeful integration need not maximize the number of different aspects: further checking of an already used aspect may be more valuable than visiting an unrelated or unreliable one. Full achieves the highest recognition accuracy among the tested policies in 9 of 9 paired configurations. These are descriptive results across a small number of independent seeds; we make no statistical significance claim.

\paragraph{Robustness to different observation conditions.}

\begin{table}[t]
\centering\small
\caption{Recognition accuracy (\%) by observation condition at the maximum invocation budget.}
\label{tab:seci_scenarios}
\resizebox{\columnwidth}{!}{%
\begin{tabular}{lrrrr}
\toprule
Method & Routine & Ambiguous & Noisy & Incomplete \\
\midrule
RepeatedSameModel & 6.44 & 6.23 & 4.49 & 6.09 \\
RandomSelection & 99.35 & 98.19 & 90.63 & 83.08 \\
FixedSequential & 99.35 & 98.19 & 90.63 & 84.10 \\
FixedQualityAware & 99.35 & 98.19 & 90.63 & 78.29 \\
Full (ours) & 99.65 & 99.38 & 95.93 & 90.28 \\
\bottomrule
\end{tabular}}
\end{table}
Table~\ref{tab:seci_scenarios} shows that all multi-aspect methods perform well in the routine condition. However, when some observations are noisy or missing, the additional benefit of dynamic selection is more apparent. Compared with FixedSequential, Full gains 5.30 percentage points in the noisy condition and 6.18 percentage points in the incomplete condition. These differences show how the robot can use other knowledge sources when its first source is unreliable or some aspects are unavailable; they do not require that every available aspect be consulted.

\paragraph{Corroboration, supplementation and correction.}
The initial event prediction can be correct while the evidence is insufficient to answer the requested question. We therefore separately evaluate the episodes with an initially correct prediction. Across the paired configurations there are 791 such episodes per method, with the same membership because the first cue and the initial inference are shared. In this conditional subset, the initial recognition is correct by definition; subsequent observations can retain it, provide missing requested attributes, or occasionally lead to regression. The complementary subset, in which the initial prediction is incorrect, measures actual correction of the event identity.

\begin{table}[t]
\centering\small
\caption{Outcome-conditioned evaluation (\%). Task columns refer only to initially correct event predictions; Retain is the final retention of those predictions; Recover is the correction rate among initially incorrect predictions. Means of configuration-level conditional rates.}
\label{tab:seci_correction_cognition}
\resizebox{\columnwidth}{!}{%
\begin{tabular}{lrrrrr}
\toprule
Method & Task@1 & Task@4 & Task@8 & Retain & Recover \\
\midrule
RepeatedSameModel & 4.79 & 4.53 & 4.62 & 96.58 & 1.46 \\
RandomSelection & 4.79 & 79.95 & 96.79 & 97.05 & 92.61 \\
FixedSequential & 4.79 & 82.28 & 96.78 & 97.05 & 92.88 \\
FixedQualityAware & 4.79 & 86.44 & 95.60 & 95.73 & 91.42 \\
Full (ours) & 4.79 & 88.60 & 98.30 & 98.42 & 96.20 \\
\bottomrule
\end{tabular}}
\end{table}
As Table~\ref{tab:seci_correction_cognition} shows, Full completes only 4.79\% of tasks in the initially correct subset after the first observation, but 98.30\% after complementary observations. RepeatedSameModel obtains only 4.62\% in this subset. Thus a correct initial event identity does not guarantee a complete answer; evidence from other aspects can still be necessary. In the initially incorrect subset, Full corrects 96.20\% of event predictions, compared with 92.61\% for RandomSelection. Together these conditional outcomes provide evidence for supplementation and correction, rather than treating additional cognition solely as an error-triggered process. Initial correctness is retrospective correctness of the top prediction, not a guarantee of high subjective confidence.

\paragraph{Recognition through multiple contextual cues.}
The same event may be brought to mind by different contextual factors at different times. The grouped evaluation starts each event draw separately from every aspect and measures whether all starts eventually identify the same correct event. As shown in Table~\ref{tab:seci_final_cognition}, Full achieves 78.66\% all-cue success, compared with 65.32\% for the strongest non-Full baseline on this metric, an improvement of 13.33 percentage points. This is stricter than ordinary event accuracy: a group fails if any of its cue-conditioned episodes fails. The result supports multiple cue-dependent paths to recognition, followed by the activation of complementary mappings. It does not establish spontaneous cue discovery in a continuously operating physical environment, since the initial cues are explicitly supplied by the simulator.

\subsection{Summary of Verification}
\label{subsec:seci_verification_summary}
The two experimental groups support complementary aspects of the framework. The first demonstrates that independently acquired models and mappings can be abstracted, consolidated, differentiated and corrected, and that relationships among them can be further refined. The second shows that different aspect-specific mappings can be activated and integrated to supplement and correct a robot's understanding, enabling more reliable event recognition and task completion from diverse initial cues. The advantage of targeted activation is most useful when observation budgets are limited or evidence is unreliable. The controlled settings also reveal limitations: statistical methods can match LLM-guided relation discovery for simple numerical relations, the single-seed pilot subtests require broader replication, and the historical-event task uses a fixed synthetic archive and explicit observation interfaces. The results support the proposed mechanisms under controlled conditions. They do not separately establish the effectiveness of integrating multiple stochastic semantic outputs generated by the same LLM-based function, nor do they establish general-purpose autonomous knowledge acquisition or physical task completion in arbitrary real-world environments.

\section{Conclusion}
This paper proposed a Knowledge Evolution and Multi-aspect Cognitive Integration (KEMCI) framework for autonomous robots to progressively acquire, evolve and integrate functional knowledge through experience in complex environments. The framework treats reusable functional knowledge independently of its implementation, including small models, explicit mappings and LLM-based mechanisms producing one or multiple outputs. It continuously evolves relationships among knowledge units and their outputs, including outputs from the same unit, through commonality-driven abstraction, redundancy consolidation, differentiation of overlapping and conflicting knowledge, and experience-based correction. Furthermore, it dynamically activates complementary knowledge from different aspects to corroborate existing cognition, supplement missing information, and correct erroneous recognition. Different contextual factors can also trigger cognition of the same historical event. Controlled simulations using small models and learned mappings demonstrate that knowledge relationship evolution extends the applicability of acquired knowledge, while multi-aspect cognitive integration improves recognition accuracy, cognitive completeness, and task success. Future work will investigate the explicit evaluation of multi-output LLM-based functions and the continuous interaction between knowledge evolution and multi-aspect cognition in autonomous robots operating in open and dynamic physical environments.


\ifCLASSOPTIONcaptionsoff
  \newpage
\fi

\bibliographystyle{IEEEtran}
\bibliography{ref}

%

\begin{IEEEbiography}{Hong Su}
  received the MS and PhD degrees, in 2006 and 2022, respectively, from Sichuan University, Chengdu, China. He is currently a researcher of Chengdu University of Information Technology Chengdu, China. His research interests include LLM and autonomous robots.
\end{IEEEbiography}




\end{document}